\documentclass[10pt,twocolumn,letterpaper]{article}

\usepackage[pagenumbers]{cvpr}

\usepackage{cuted}
\usepackage{caption}

\usepackage{booktabs}
\usepackage{multirow}
\usepackage{colortbl}
\definecolor{rankA}{RGB}{166,216,166}
\definecolor{rankB}{RGB}{205,233,205}
\definecolor{rankC}{RGB}{232,245,232}
\newcommand{\rA}{\cellcolor{rankA}}
\newcommand{\rB}{\cellcolor{rankB}}
\newcommand{\rC}{\cellcolor{rankC}}
\definecolor{ours}{RGB}{0,114,178}
\usepackage{amsmath,amssymb}

\definecolor{cvprblue}{rgb}{0.21,0.49,0.74}
\usepackage[pagebackref,breaklinks,colorlinks,allcolors=cvprblue]{hyperref}

\def\confName{CVPR}
\def\confYear{2027}

\title{Initializing Kolmogorov--Arnold Networks by Weight-Space Programming}

\author{Tomoyasu Shimada \qquad Shogo Sato \qquad Kazuhiko Murasaki \qquad Takashi Sano\\
NTT, Inc.}

\begin{document}
\maketitle
\begin{strip}
\centering
\includegraphics[scale=1.05]{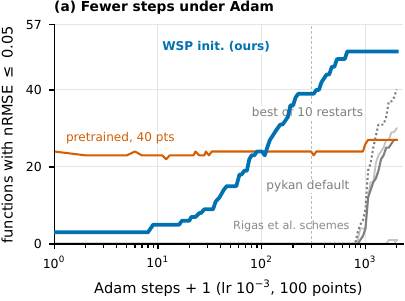}\hspace{1.0cm}%
\includegraphics[scale=1.05]{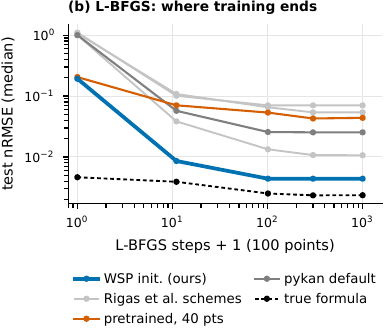}
\captionsetup{hypcap=false}
\captionof{figure}{\textbf{LLMs write the structure; gradients polish the numbers.}
(a)~Under Adam (learning rate $10^{-3}$), written KANs reach nRMSE 0.05 on most functions within 300 steps (dashed); from random starts no function, after averaging its seeds, reaches it before 800 steps, and no single run before 550.
(b)~Under L-BFGS, the written start (\textcolor{ours}{blue}) ends below the \texttt{pykan} default, the scale-based schemes of Rigas et al.\ (light gray) and pretraining; dashed: built from the true formula.
Both panels: 57 random compositions, 100 training points; one value per function after averaging its writes or seeds.}
\captionsetup{hypcap=true}
\label{fig:teaser}
\end{strip}

\begin{abstract}
Kolmogorov--Arnold Networks (KANs) learn a univariate function on every edge, and where their training ends depends strongly on where it starts.
Rigas et al.\ showed this dependence and improved training by choosing the scale of the initial weights, which they linked to a well-conditioned neural tangent kernel (NTK).
A scale, however, carries no information about the target, so every random start must still find the univariate pieces the target is made of.
We instead initialize KANs by weight-space programming (WSP): a large language model (LLM) sees 40 samples of the target and writes all KAN weights in one reply, without tools or gradients, and standard training starts from these weights.
In exploratory experiments on 57 random compositions generated for this study, with 100 training points, WSP initialization makes KAN training more reliable.
Under L-BFGS, 2\% of written runs end above half the error of a constant predictor, against 10\% from the \texttt{pykan} default and 13--27\% from our reimplementation of the schemes of Rigas et al., and a single written start ends at 1.09$\times$ the error of the best of ten random restarts (95\% CI [0.74, 1.61]), so neither is clearly better.
Under Adam, the optimizer Rigas et al.\ used, it beats that best of ten (0.36$\times$).
KANs are also easier to write than MLPs: in a pre-registered contrast at equal parameter count and equal structural information, written KANs have 0.71$\times$ the error of written MLPs before training; after training, both with L-BFGS, WSP-initialized KANs have 0.11$\times$ the error of WSP-initialized MLPs (exploratory).
\end{abstract}

\section{Introduction}
\label{sec:intro}

Kolmogorov--Arnold Networks (KANs)~\cite{liu2024kan} place a learnable univariate function, usually a B-spline, on every edge, and their nodes sum their inputs.
Each edge of a trained KAN can be read as a one-dimensional part of the target, but KAN training is fragile.
KAN-based vision transformers diverge without special care~\cite{yang2024kat}, and physics-informed KANs diverge with depth~\cite{rigas2025deeppikan}.
Rigas et al.~\cite{rigas2026kaninit} showed that initialization strongly affects KAN training: they proposed power-law, Glorot-style and LeCun-style schemes that set the scale of the initial weights, and linked the successful ones to a well-conditioned neural tangent kernel (NTK).
On small regression problems we find that these schemes do not make training reliable.
From the default initialization of \texttt{pykan}, the reference implementation of KANs~\cite{liu2024kan}, one L-BFGS run in ten ends above half the error of a constant predictor, and from the schemes of Rigas et al.\ 13--27\% of runs do. For the default, ten times more training does not rescue these runs.

A scale says nothing about the target, so from any random start training must still find the univariate pieces of the target.
Finding them is a symbolic task.
Given a few samples of $y=\exp(\sin\pi x_1+x_2^2)$, a person or an LLM can guess ``a sine of $x_1$ plus a square of $x_2$, passed through an exponential'' without fitting anything, and in a KAN each of these pieces is one edge.
Recent work on \emph{weight-space programming} (WSP) shows that frontier LLMs can write raw network weights directly~\cite{takehi2026wsp}; it has targeted MLPs, CNNs, transformers and recurrent and state-space models, but not KANs~\cite{goworek2026replicating,ok2026nontransformers}.

We propose \emph{WSP initialization} for KANs, in which an LLM (Claude Opus~5.5) reads 40 samples $(x_1,x_2,y)$ of an unknown function and the KAN specification and writes every KAN weight in one reply, without tools or gradients; standard gradient training then starts from these weights.
The written network is imprecise, but on the functions of the form $g(h_1(x_1)+h_2(x_2))$ its edges correlate with the true inner pieces with a median $|\rho|$ of 0.98 (correlation cannot separate nearly collinear parts such as $\cos 2z$ and $z^2$), and its remaining error lies in their values.
Unlike scale-based schemes, WSP sets the \emph{content} of the initial weights.

In exploratory experiments, we test WSP initialization on 57 random two-variable compositions generated for this study, with 100 training points (Rigas et al.\ used 4000), against the \texttt{pykan} default, our reimplementation of the schemes of Rigas et al.\ and a KAN pretrained by gradient descent on the 40 samples the LLM sees.
Under L-BFGS, 2\% of written runs fail, against 10\% from the default, and the final errors of three starts of the same function differ by a median factor of 1.8, against 9.3 for the default; written starts also end with lower error than every other single-start initialization (\cref{fig:teaser}(b)).
A single written start ends at 1.09$\times$ the error of the best of ten random restarts selected by training error (95\% CI [0.74, 1.61]), so neither is clearly better.
Under Adam with learning rate $10^{-3}$, the setting of Rigas et al., it beats the best of ten (0.36$\times$) and needs fewer steps: most written runs reach nRMSE 0.05 within 300 steps, which no random start does (\cref{fig:teaser}(a)).

KANs are also the easier network to write.
In pre-registered contrasts at matched parameter count and matched structural information, written KANs have 0.71$\times$ the error of written MLPs before any training, and after training with the same optimizer the WSP-initialized KAN has 0.11$\times$ the error of the WSP-initialized MLP (exploratory).
A likely reason is that in a KAN each univariate piece of the target occupies one edge, whereas in an MLP it is spread over many dense weights (\cref{sec:discussion}).

Our contributions are:
\begin{itemize}
\item \textbf{WSP initialization for KANs.} An LLM writes all initial weights from 40 samples, and gradient training starts from them.
\item \textbf{Reliable KAN training.} Written starts fail less often than the default and the scale-based schemes of Rigas et al.\ and, under L-BFGS, vary less, and one written start does not differ significantly from the best of ten random restarts under L-BFGS (1.09$\times$, CI [0.74, 1.61]) and ends below it under Adam (0.36$\times$).
\item \textbf{KANs are easier to write than MLPs.} At equal parameters and structural information, written KANs are more accurate than written MLPs.
\end{itemize}

\section{Related Work}
\label{sec:related}
\begin{figure*}[t]
\centering
\includegraphics[width=\textwidth]{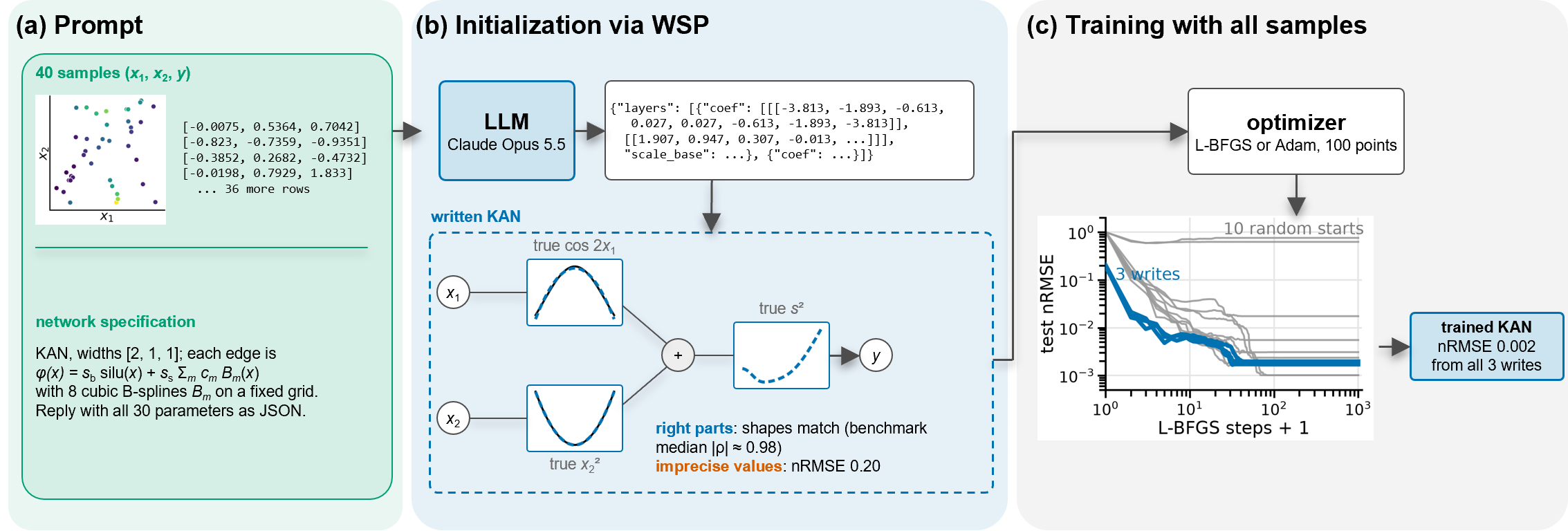}
\caption{\textbf{Initialization via WSP, then training, on one example.}
(a)~The writer sees 40 samples and the network specification of the target $y=(\cos 2x_1+x_2^2)^2$, a function whose written error is close to the benchmark median.
(b)~In one reply and without tools, the LLM returns all 30 parameters; the written edges (blue dashed) resemble the true pieces up to scale and shift, while the output is still imprecise.
(c)~The written KAN is then trained on the 100 training points. We asked the LLM three times; all three replies (blue, ``3 writes'') end at nRMSE 0.002, while the \texttt{pykan} default with ten random seeds (gray) ends anywhere between 0.001 and 0.76.}
\label{fig:overview}
\end{figure*}

\paragraph{Weight-space programming.}
Takehi \etal~\cite{takehi2026wsp} introduced WSP as the observation that LLMs can natively read and write network weights.
Follow-up work replicates the effect and compiles programs into weights~\cite{goworek2026replicating}.
It also writes vision networks directly: an LLM-written MNIST MLP reaches 49.6\% accuracy~\cite{goworek2026replicating}, and raw-pixel CIFAR-10 networks reach 21--28\%~\cite{ok2026nontransformers}.
Other work writes CNNs for medical imaging~\cite{lindholz2026medical}, writes PINN-style solvers for PDEs~\cite{sato2026physics2weight}, and adds experimental feedback loops~\cite{li2026weightloop}.
Ahmed cautions that what LLMs read from weights can be prior-driven template matching~\cite{ahmed2026wsp}; to limit this, we test on random compositions generated for this study instead of published formulas.
Written weights have also served as a starting point for optimization: a written text classifier initializes gradient descent on 100 labeled articles~\cite{ok2026nontransformers}, and written quantum-circuit angles warm-start a classical optimizer~\cite{kundu2026vqc}.
These are single demonstrations on MLP-, CNN- and transformer-style networks or circuits; we compare WSP initialization with the published initialization schemes of one architecture on 57 functions.
To our knowledge, no prior work writes KANs.

\paragraph{Compiled and constructed networks.}
Tracr compiles RASP programs into transformer weights~\cite{lindner2023tracr}.
For KANs, \texttt{kanpiler}~\cite{liu2024kan2} converts symbolic formulas into KANs.
Ni~\etal~\cite{ni2026kancod} construct spline KANs without gradients from \emph{known} decompositions, and argue that the KAN advantage is a structural bias towards targets built from one-input components.
Our random compositions belong to that favorable class, and we discuss this in \cref{sec:discussion}.
Unlike these works, our writer never sees the formula, only samples.
The closest use of LLMs with KANs is KAN-LEx~\cite{harvey2026kanlex}, where a multimodal LLM looks at plots of the edge functions of a \emph{trained} KAN and proposes symbolic forms for them; the LLM acts after training and does not set any weight, whereas in WSP initialization it writes every weight before training.

\paragraph{Training and initializing KANs.}
KANs~\cite{liu2024kan} replace fixed node activations with learnable edge functions and show fast scaling on compositional targets.
Fair comparisons find advantages mostly on symbolic-formula tasks~\cite{yu2024kanormlp}.
Their training is less stable than that of MLPs~\cite{sohail2024kantraining}, and at scale it becomes slow or diverges~\cite{yang2024kat,raffel2025flashkat,shukla2024fair}.
Rigas \etal~\cite{rigas2026kaninit} derive LeCun- and Glorot-style variance-preserving schemes for spline KANs and find an empirical power-law scheme that improves accuracy across function fitting and PDE benchmarks; for deep physics-informed KANs, a variance-preserving initialization improves stability over the default~\cite{rigas2025deeppikan}.
All of these schemes set the \emph{scale} of random parameters.
WSP initialization instead writes the edge functions from samples of the target, and we compare it with these schemes in \cref{sec:warmstart}.

\section{Setup}
\label{sec:setup}

\Cref{fig:overview} shows the method on one example: the LLM writes the KAN, and gradient training starts from it.

\paragraph{Task.}
The writer receives $n{=}40$ samples $(x_1,x_2,y)$ of an unknown function, with inputs scaled to $[-1,1]$ and $y$ standardized by the shown points, all rounded to four decimals.
It also receives the network specification and must reply with the weights as JSON.
No code execution, tools or forward passes are allowed.
We build the network from the reply without modification.
The score is the normalized RMSE on 1000 held-out points, $\mathrm{nRMSE}=\mathrm{RMSE}/\mathrm{RMSE}_{\text{const}}$, where the constant predictor outputs the mean of the shown points.
Replies that cannot be parsed or have the wrong shape count as failures; there were none.

\paragraph{Writer.}
We use Claude Opus~5.5 through the Claude Code CLI in non-interactive mode, following~\cite{ahmed2026wsp}.
Each call runs in a fresh, empty folder, with tools, MCP servers, slash commands, project files, memory and session saving disabled.
A probe confirmed that no project instructions or memory are visible to the writer.
The residual context is a one-line system prompt, the date, the OS and the model name.

\paragraph{Benchmark.}
The \emph{main set} contains 57 random compositions built from unary parts $\{\sin(\pi z),\cos 2z,z^2,z^3,\tanh 2z,\sinh z\}$ and outer parts $\{e^{0.8s},\tanh1.5s,\sin1.5s,s^2\}$.
Family A (30 functions) has the form $g(h_1(x_1)+h_2(x_2))$, with an outer part $g$ and two different unary parts $h_1,h_2$, and KAN shape $[2,1,1]$.
Family B (27 functions) has the form $p(x_1+x_2)+q(x_1-x_2)$, with two different unary parts $p,q$, and KAN shape $[2,2,1]$; of the 30 ordered pairs, the 3 used in a 6-function pilot set are excluded.
All functions are drawn with a fixed random seed, without duplicates and disjoint from the pilot set.
We also report the 10 standard KAN-paper tasks~\cite{liu2024kan} descriptively.

\paragraph{Conditions.}
KANs follow the convention of \texttt{pykan}~0.2.8, the reference implementation of~\cite{liu2024kan}, with $G{=}5$ and $k{=}3$.
Each edge is $\phi(x)=s_b\,\mathrm{silu}(x)+s_s\sum_m c_m B_m(x)$, with eight coefficients per edge.
We compare five conditions:
\begin{itemize}
\item \texttt{kan}: direct coefficients, plus a structure sentence that states the KAN layer widths;
\item \texttt{kan\_nostruct}: the same, without the sentence;
\item \texttt{kan\_mism}: a $[2,1,1]$ shape for $[2,2,1]$ targets, which cannot represent them;
\item \texttt{mlp}: a $\tanh$ MLP $[2,w,w,1]$ with the largest $w$ whose parameter count, biases included, does not exceed that of the KAN ($w{=}3$, 25 parameters, against 30 for $[2,1,1]$; $w{=}5$, 51 parameters, against 60 for $[2,2,1]$);
\item \texttt{mlp\_skel}: the same MLP plus the identical structure sentence.
\end{itemize}
The 40 points, standardization and test set are identical across conditions.

\paragraph{Initialization protocol.}
To use a written KAN as an initialization, we load its weights into \texttt{pykan} and train on the first 100 points of the same sample stream; the 40 points the writer saw are the first 40 of these, so the LLM sees no extra data.
Training uses \texttt{pykan}'s L-BFGS (learning rate 1, history 10, strong-Wolfe line search, convergence tolerances $10^{-32}$) with grid updates disabled (\cref{sec:warmstart} repeats the benchmark with them enabled), and we record test nRMSE after 0, 10, 100, 300 and 1000 steps.
WSP initialization uses the writes of the \texttt{kan} condition; each function has three independent writes, and we report their geometric mean.
We compare against single-start initializations of the same KAN:
the \texttt{pykan} default initialization (10 seeds), which fits the spline coefficients to uniform noise of amplitude $0.15/G$ at the grid points and sets $s_b\sim U(-1/\sqrt{n_{\text{in}}},1/\sqrt{n_{\text{in}}})$ and $s_s=1/\sqrt{n_{\text{in}}}$, where $n_{\text{in}}$ is the number of inputs of the layer (this follows the idea of the ``baseline initialization'' of~\cite{rigas2026kaninit}, a near-zero spline and random base weights, but differs from it in detail);
our \texttt{pykan} reimplementation of the power-law scheme of Rigas et al.~\cite{rigas2026kaninit} with $(\alpha,\beta)\in\{(0.25,1.0),(0.25,1.75)\}$, of their Glorot-style scheme and of the numerical variant of their LeCun-style scheme (5 seeds each; their normalized variant changes the spline basis itself and is not an initialization of the same network);
a KAN pretrained by 100 L-BFGS steps on the same 40 points from the default initialization, which tests whether the written start does more than fit the 40 points;
and, as an upper reference, an \emph{oracle} built from the true formula without gradients, in the style of~\cite{ni2026kancod}, where every edge is set to the known univariate piece.
Seeded initializations are averaged in log space per function.
As a secondary reference we also report \emph{best of ten restarts}: the default seed with the lowest training error at the given step, which uses no test data.
The initialization benchmark was added after the pre-registered contrasts and is dated as an amendment; it is exploratory.

\paragraph{Generality checks.}
After the main results we added, as a dated and exploratory amendment, the experiments that initialization studies usually report~\cite{rigas2026kaninit}.
All of them reuse the writer, the 40 shown points, the training data, the baselines and the aggregation of the initialization benchmark, and they were fixed before any written network was scored.
(A) \emph{Generic shapes}: the writer receives no structure sentence and every function gets the same shape: $[2,5,1]$ with $G{=}5$ (three writes per function), $[2,5,1]$ with $G{=}10$ and $[2,3,3,1]$ (one write each), and $[2,8,8,1]$, the small network of~\cite{rigas2026kaninit}, on 12 randomly drawn functions (three writes each).
(B) \emph{Feynman equations}: the 20 dimensionless equations of~\cite{rigas2026kaninit} with two or three inputs in $U(-1,1)$ and shape $[n,5,1]$ (three writes each); because these formulas are famous, we treat them as descriptive.
(C) \emph{Adam}: the main writes and baselines trained with Adam (learning rate $10^{-3}$, as in~\cite{rigas2026kaninit}) for 2000 steps; in a later dated amendment, recorded after a look at the coarse checkpoints, we rerun this setting and L-BFGS logging the test error after every step, to measure convergence speed.
(D) \emph{Neural tangent kernel}: the eigenvalues of the empirical NTK $JJ^\top$ on the 100 training points at initialization, on the $[2,5,1]$ shape of (A).

\paragraph{Pre-registration and statistics.}
Prompts and code were hashed and frozen before the main run.
We report three of the pre-registered primary contrasts, C1--C3, which are paired, per-function differences in $\log\mathrm{nRMSE}$.
We test them with two-sided sign tests and bootstrap 95\% CIs; $p$-values are Holm-corrected over the full pre-registered family of contrasts.
All amendments are dated in the pre-registration, including an interim look at sample~1.
As fixed in the amendment that records the interim look, and therefore after seeing sample~1, the final analysis averages three LLM samples per function for \texttt{kan} and \texttt{mlp\_skel} (C1), and uses one sample for \texttt{kan\_nostruct}, \texttt{kan\_mism} and \texttt{mlp}.

\begin{table*}[t]
\centering\footnotesize
\setlength{\tabcolsep}{5pt}
\begin{tabular}{lrrrrrcc}
\toprule
& \multicolumn{2}{c}{test nRMSE (median)} & reach 0.05 & failed runs & spread of & \multicolumn{2}{c}{WSP-KAN / this (end)}\\
\cmidrule(lr){2-3}\cmidrule(lr){7-8}
Initialization & step 0 & end & (end) & (end) & 3 starts & ratio [95\% CI] & WSP-KAN better\\
\midrule
\multicolumn{8}{l}{\emph{KAN, L-BFGS on 100 points (end = step 1000)}}\\
\textbf{WSP init.\ (ours)} & \rB{0.1926} & \rA{0.0044} & \rA{54} & \rA{2.3\%} & \rA{1.8$\times$} & -- & --\\
\texttt{pykan} default & 1.0026 & 0.0253 & \rB{39} & \rB{10.4\%} & \rC{9.3$\times$} & 0.20 [0.13, 0.31] & 53/57\\
power-law (0.25, 1.0) & 1.0000 & \rC{0.0192} & \rC{36} & 13.3\% & 11.4$\times$ & 0.19 [0.13, 0.29] & 52/57\\
power-law (0.25, 1.75) & 1.0021 & \rB{0.0107} & \rC{36} & \rC{13.0\%} & \rB{7.5$\times$} & 0.26 [0.18, 0.39] & 49/57\\
Glorot-style & 1.0745 & 0.0539 & 26 & 27.4\% & 25.3$\times$ & 0.08 [0.05, 0.13] & 56/57\\
LeCun-style & 1.1030 & 0.0703 & 27 & 26.3\% & 22.6$\times$ & 0.08 [0.05, 0.13] & 56/57\\
pretrained, 40 pts & \rC{0.2049} & 0.0439 & 30 & 15.8\% & -- & 0.14 [0.08, 0.24] & 51/57\\
\midrule
\multicolumn{8}{l}{\emph{Parameter-matched MLP, Adam on 100 points (end = step 3000; pre-registered primary setting)}}\\
WSP init. & 0.2946 & 0.0678 & 18 & 1.8\% & 1.7$\times$ & 0.06 [0.04, 0.09] & 56/57\\
PyTorch default & 1.0507 & 0.0631 & 21 & 0.2\% & 1.4$\times$ & 0.07 [0.05, 0.11] & 54/57\\
Xavier & 1.3134 & 0.0770 & 18 & 0.4\% & 1.9$\times$ & 0.06 [0.04, 0.10] & 54/57\\
He & 1.1535 & 0.0706 & 19 & 0.7\% & 1.9$\times$ & 0.07 [0.05, 0.10] & 54/57\\
pretrained, 40 pts & \rA{0.1599} & 0.0411 & 33 & 0.0\% & -- & 0.12 [0.08, 0.18] & 51/57\\
\midrule
\multicolumn{8}{l}{\emph{References (not single-start initializations)}}\\
KAN best of 10 restarts & 0.9726 & 0.0039 & 56 & -- & -- & 1.09 [0.74, 1.61] & 29/57\\
MLP best of 10 restarts & 0.9875 & 0.0483 & 30 & -- & -- & 0.11 [0.07, 0.16] & 54/57\\
KAN oracle (true formula) & 0.0046 & 0.0023 & 57 & 0.0\% & -- & 2.37 [1.71, 3.48] & 16/57\\
\bottomrule
\end{tabular}
\caption{\textbf{WSP initialization fails least and varies least among single-start KAN initializations.} Test nRMSE on the 57 main functions before training (step 0) and at the end of training, averaged per function in log space (three writes for WSP, seeds otherwise), median over functions. Power-law, Glorot-style and LeCun-style (numerical variant) are the schemes of Rigas et al.~\cite{rigas2026kaninit}. Reach 0.05: functions with averaged end nRMSE at most 0.05. Failed runs (share of runs ending above nRMSE 0.5) and spread (largest over smallest end nRMSE among three starts of a function, averaged over all triples of its starts, median over functions) are exploratory (\cref{sec:warmstart}). Ratio: paired geometric mean of the WSP-initialized KAN over the row at the end, bootstrap CI; ratios against MLP rows compare two architectures under their own optimizers and are exploratory. Best of 10: default seed with the lowest training error. Shading: three best single-start initializations per column across both architectures, and among KAN initializations for failed runs and spread (darker is better).}
\label{tab:warmstart}
\end{table*}

\section{Results}
\label{sec:results}

\subsection{Feasibility}
All 390 calls in the first sample produced valid networks; none failed to parse or had the wrong shape.
A KAN write in sample~1 takes a median of 54\,s.
A write produces a median of 4.2k output tokens for the 30 parameters of a family-A network and 6.7k for the 60 of family B; the weights themselves take about 260 and 440 tokens, and the rest is the model's reasoning.

\subsection{WSP as a KAN initialization}
\label{sec:warmstart}

\begin{figure}[t]
\centering
\includegraphics[width=\linewidth]{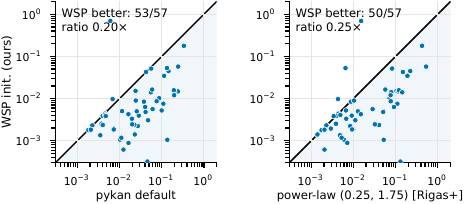}
\caption{\textbf{WSP initialization is better on most functions.} Test nRMSE after 100 L-BFGS steps, one point per function, WSP initialization against the \texttt{pykan} default (left) and the strongest scale-based scheme (right). Points below the diagonal (shaded) are functions where WSP initialization is better.}
\label{fig:paired}
\end{figure}

\Cref{tab:warmstart}, \cref{fig:teaser}(b) and \cref{fig:paired} compare WSP initialization with the alternatives described in \cref{sec:setup}.

\paragraph{Fewer failed runs.}
Of the 570 individual default runs, 59 (10\%) end above nRMSE~0.5 after 1000 steps, against 4 of the 171 written runs (2\%).
The schemes of Rigas et al.\ fail more often than the default (13\% for the power-law schemes, 26--27\% for the Glorot-style and LeCun-style schemes), and so does pretraining on the 40 points (16\%).
Written starts also vary less: across three starts of the same function, the largest final error is a median 1.8$\times$ the smallest for WSP, against 9.3$\times$ for the default and 7.5--25$\times$ for the other schemes, and the ratio exceeds 10 on 14 functions for WSP against 28 for the default.
The three WSP starts are three independent writes, so this spread includes the variation of the LLM.

\paragraph{Lower error.}
On the main functions, WSP initialization has lower error than every single-start initialization.
After 100 steps its error is 0.20$\times$ that of the \texttt{pykan} default (53/57 functions, sign test $p<10^{-11}$), 0.19$\times$ and 0.25$\times$ that of the two power-law schemes, 0.08$\times$ that of the Glorot-style and LeCun-style schemes and 0.13$\times$ that of pretraining on the 40 shown points (all $p<10^{-8}$).
At the end of training it reaches nRMSE~0.05 on 54 of 57 functions, whereas no other single-start initialization exceeds 39.
Functions differ in difficulty by three orders of magnitude under every initialization, so we compare them function by function (\cref{fig:paired}).
WSP initialization loses on four functions, and by a wide margin only on one (\texttt{mA10}, where all three writes end above nRMSE 0.39); the gain is larger on family B (0.11$\times$) than on family A (0.34$\times$).

\paragraph{More training does not close the gap.}
From step 100 to step 1000, the ratios stay the same (0.20$\times$ against the default, 0.08--0.26$\times$ against the other schemes, 0.14$\times$ against pretraining), and the number of default runs above nRMSE~0.5 grows from 54 to 59.
Bad starts end in poor solutions instead of stalling temporarily.
The scale-based schemes, which set no edge to a piece of the target, do not prevent these failures (13--27\% of runs, \cref{tab:warmstart}).

\paragraph{Pretraining on the same samples does not help.}
A KAN pretrained by gradient descent on the 40 shown points is no worse than the written KAN at step~0 (WSP/pretrained 1.62$\times$, CI [0.97, 2.73]), yet after training it is no better than the default initialization and worse on average (1.51$\times$, CI [1.03, 2.19]; better on 24/57 functions).
Before training, the written KAN is no more accurate than the pretrained one, yet it ends lower, so the error at step 0 does not explain its benefit.
On family A, its edges correlate with the true inner pieces (\cref{sec:mechanism}), and the ablations below tie the benefit to the written edge shapes.

\paragraph{How close to knowing the formula?}
The oracle starts at a median nRMSE of 0.0046, against 0.19 for the written KAN, and ends at 0.0023.
After training, WSP initialization remains 2.37$\times$ above the oracle (16/57 functions better, $p=0.001$), so the LLM does not recover everything the true formula provides.
Most of the oracle's step-0 advantage, however, disappears within 100 steps, while every scale-based initialization stays 9--29$\times$ above the oracle.

\paragraph{Restarts.}
Random restarts are the usual remedy for dependence on the seed.
Selecting the best of ten default restarts by training error lowers the final error of the default by 5.35$\times$ and raises the number of functions that reach nRMSE~0.05 at the end from 39 to 56: on these problems, where KAN training ends depends on the seed.
Against this best of ten, a single WSP initialization ends at 0.95$\times$ (CI [0.65, 1.37]) after 100 steps and 1.09$\times$ (CI [0.74, 1.61]) after 1000; the difference is not significant, and the intervals do not establish equivalence.
The written start needs one training run; the best of ten needs ten and a comparison of their training errors.

\paragraph{Grid updates.}
Our protocol disables the grid updates that \texttt{pykan} performs by default.
Turning them on for every condition, with \texttt{pykan}'s default schedule (ten updates from the 100 training points during the first 50 steps), does not favor the alternatives.
It raises the final error of the default initialization by 2.2$\times$ and of the power-law schemes by 2.4--2.9$\times$, leaves the Glorot- and LeCun-style schemes nearly unchanged (0.88$\times$ and 0.86$\times$, n.s.), and raises that of WSP initialization by 1.5$\times$.
With grid updates, WSP initialization still ends 6--10$\times$ below every single-start initialization (0.10--0.17$\times$, better on 42--54/57 functions) and has 1.00$\times$ the error of the best of ten.
Five of the 1938 runs, all with baseline initializations, stopped with an error inside the grid update and are excluded; counting them and the runs without a final value as failures (nRMSE 10) gives 0.10--0.16$\times$ (42--54/57).

\paragraph{MLPs.}
The pre-registration also fixed the same benchmark for the parameter-matched MLP, initialized from the \texttt{mlp\_skel} writes that enter contrast C1 (three samples), with the PyTorch default (10 seeds), Xavier and He initialization (5 seeds each) and pretraining on the 40 points as alternatives (\cref{tab:warmstart}); Adam uses a cosine schedule, and L-BFGS one iteration per step with history 100.
Under the pre-registered setting (Adam, learning rate $10^{-2}$, 3000 steps), WSP initialization gives the MLP no gain: it ends at 1.15$\times$ the error of the default (CI [0.95, 1.39], 22/57), and does not differ significantly from Xavier and He (0.99$\times$ and 1.08$\times$).
Under L-BFGS it ends 2.2--2.3$\times$ worse than every random scheme after 1000 steps (better on 11--15/57).
At smaller learning rates, where random starts have not yet converged after 3000 steps, written MLPs help (0.72$\times$ the default at $3\times10^{-3}$ and 0.37$\times$ at $10^{-3}$).
Random MLP starts rarely fail under the pre-registered setting (0.2--0.7\% of runs above nRMSE 0.5), so there is little dependence on the start for WSP to reduce.
Across architectures, the WSP-initialized KAN ends with 0.06--0.07$\times$ the error of the MLP from the default, Xavier, He and WSP initializations (54--56/57 functions), but the two architectures use different optimizers here; with L-BFGS for both, the ratio is 0.11$\times$ against the WSP-initialized MLP (49/57) and 0.25--0.27$\times$ against the random and pretrained MLP initializations (41--45/57). Both comparisons are exploratory.

\paragraph{Standard tasks.}
With an earlier protocol (sample-1 writes, three seeds), written KAN initializations also help on the 10 standard KAN tasks (0.54$\times$ random, 19/30), except on the Jacobi elliptic function \texttt{sn}, where they end 12--50$\times$ worse than random.

\paragraph{Cost.}
Writing takes a median of 45\,s and US\$0.12 of API usage per network (171 writes used as initializations), whereas 1000 L-BFGS steps on these small KANs take about 12\,s, so at this scale WSP does not save wall-clock time against ten restarts.
Given the same wall time, which allows a median of four default runs, WSP ends at 0.73$\times$ the best of those runs (CI [0.50, 1.09], 38/57), which is not significant.
At this scale, the benefit is that a single start rarely fails; we did not test settings where each training run is expensive.

\subsection{What does the LLM get right?}
\begin{table}[t]
\centering\footnotesize
\setlength{\tabcolsep}{2.4pt}
\begin{tabular}{lcccc}
\toprule
Contrast (A vs B) & ratio & 95\% CI & A better & $p_{\text{Holm}}$\\
\midrule
C1 \texttt{kan} vs \texttt{mlp\_skel} & \textbf{0.71} & [0.62, 0.81] & 41/57 & \textbf{0.005}\\
C2 \texttt{kan} vs \texttt{kan\_nostruct} & 0.97 & [0.83, 1.15] & 29/57 & 1.000\\
C3 \texttt{kan} vs \texttt{kan\_mism} & \textbf{0.27} & [0.21, 0.34] & 27/27 & $<$0.001\\
\bottomrule
\end{tabular}
\caption{Pre-registered contrasts on the 57 main functions. Errors are averaged in log space over three LLM samples per function (one for \texttt{kan\_nostruct} and \texttt{kan\_mism}). The ratio is the geometric mean of $\mathrm{nRMSE}_A/\mathrm{nRMSE}_B$; $p$ from two-sided sign tests, Holm-corrected over the full pre-registered family.}
\label{tab:contrasts}
\end{table}

\begin{table}[t]
\centering\footnotesize
\setlength{\tabcolsep}{3.5pt}
\begin{tabular}{rccccc}
\toprule
& \multicolumn{3}{c}{KAN} & \multicolumn{2}{c}{MLP}\\
\cmidrule(lr){2-4}\cmidrule(lr){5-6}
$n$ & written & trained & written / trained & written & trained\\
\midrule
10 & \rB{0.83} & \rC{0.85} & 1.02 [0.90, 1.18] & 0.87 & \rA{0.68}\\
20 & \rA{0.40} & 0.66 & 0.73 [0.53, 1.01] & \rC{0.64} & \rB{0.42}\\
40 & \rB{0.21} & \rC{0.24} & 1.45 [0.82, 2.59] & 0.35 & \rA{0.16}\\
100 & \rC{0.12} & \rA{0.04} & 2.97 [1.69, 5.08] & 0.23 & \rB{0.07}\\
\bottomrule
\end{tabular}
\caption{Written networks without training against networks trained on the same $n$ points (median test nRMSE over the 57 functions; one LLM sample per $n$; exploratory). The ratio is the paired geometric mean with a bootstrap CI. A trained network that diverges counts as nRMSE 10. Shading marks the three lowest errors among the four networks in each row (darker is better).}
\label{tab:sweep}
\end{table}

\begin{table*}[t]
\centering\footnotesize
\setlength{\tabcolsep}{3.2pt}
\begin{tabular}{llcccccccc}
\toprule
& & \multicolumn{2}{c}{end nRMSE (reach 0.05)} & \multicolumn{6}{c}{WSP over the row's initialization (ratio at the end of training)}\\
\cmidrule(lr){3-4}\cmidrule(lr){5-10}
Setting & functions & WSP & default & default & best of 10 & power-law & Glorot & LeCun & pretrained\\
\midrule
(A) $[2,5,1]$, $G{=}5$ & 57 & 0.0044 (53) & 0.0082 (57) & 0.61 [0.42, 0.88] & 0.66 [0.45, 0.98] & 0.49--0.50 & 0.39 & 0.27 & 0.57\\
(A) $[2,5,1]$, $G{=}10$ & 57 & 0.0063 (45) & 0.0497 (29) & 0.20 [0.13, 0.33] & 0.17 [0.10, 0.27] & 0.14--0.16 & 0.06 & 0.02 & 0.18\\
(A) $[2,3,3,1]$ & 57 & 0.0037 (52) & 0.0117 (47) & 0.32 [0.21, 0.50] & 0.34 [0.21, 0.58] & 0.19--0.25 & 0.07 & 0.02 & 0.05\\
(A) $[2,8,8,1]$ & 12 & 0.0056 (11) & 0.0090 (10) & 0.48 [0.29, 0.95] & 0.38 [0.20, 0.83] & 0.34--0.36 & 0.10 & 0.02 & 0.24\\
(C) Adam, main shapes & 57 & 0.0074 (50) & 0.0584 (27) & 0.17 [0.11, 0.28] & 0.36 [0.22, 0.56] & 0.17--0.19 & 0.03 & 0.03 & 0.17\\
(B) Feynman, $[n,5,1]$ & 20 & 0.0304 (11) & 0.0193 (13) & 0.82 [0.35, 1.83] & 0.83 [0.40, 1.71] & 0.65--0.66 & 0.47 & 0.31 & 0.75\\
\bottomrule
\end{tabular}
\caption{Generality checks (exploratory, added after the main results). (A) generic shapes without a structure sentence, the same shape for every function; (C) the main writes and baselines trained with Adam for 2000 steps; (B) Feynman equations. Training is L-BFGS for 1000 steps except in (C). Aggregation as in \cref{tab:warmstart}: per-function geometric mean over writes or seeds, then the median over functions; ratios are paired geometric means with bootstrap 95\% CIs (shown for the two main baselines). Power-law gives the range over the two settings.}
\label{tab:general}
\end{table*}

\label{sec:mechanism}
Unless stated otherwise, diagnostics in this section use the sample-1 writes.
For family A, we correlate each written first-layer edge function with the true inner piece $h_1$ or $h_2$ (Pearson correlation on 201 evenly spaced points in $[-1,1]$).
The median of the smaller of the two $|\rho|$ values is 0.98 with and without the structure sentence.
Identifying the pieces is the first bottleneck: when it fails ($|\rho|<0.95$, a threshold chosen for this diagnostic), errors jump to nRMSE 0.41--0.42.
Correlation alone overstates identification, because some parts are nearly collinear on $[-1,1]$ ($|\rho|\approx1.00$ between $\cos 2z$ and $z^2$, 0.97 between $\tanh 2z$ and $\sinh z$).
Over all three writes, the true part has the largest $|\rho|$ among the six unary parts for 108 of 180 family-A edges, and for 149 of 180 when compared only with the parts that are not collinear with it ($|\rho|<0.95$; this comparison was added after seeing the first count).
For family B, the contribution of each output edge matches $p(x_1+x_2)$ or $q(x_1-x_2)$ (median $|\rho|$ 0.99), and the true part has the largest $|\rho|$ among the 12 candidates $u(x_1\pm x_2)$ for 138 of 162 edges (145 against the non-collinear ones).
When the pieces are identified, the error lies in the \emph{numbers}.
Error on the 40 \emph{shown} points is already 0.12--0.19, close to the test error, so the problem is imprecise fitting, not overfitting.

\begin{table}[t]
\centering\footnotesize
\setlength{\tabcolsep}{3pt}
\begin{tabular}{lcccc}
\toprule
Start & end & failed & /\,WSP & /\,default\\
\midrule
WSP (unchanged) & 0.0044 & 2.3\% & -- & 0.20\\
noise, 0.1 of spread & 0.0051 & 2.3\% & 1.17 & 0.24\\
noise, 0.3 of spread & 0.0063 & 1.8\% & 1.48 & 0.30\\
first layer only & 0.0053 & 1.8\% & 1.62 & 0.33\\
last layer only & 0.0051 & 6.4\% & 1.83 & 0.37\\
edges shuffled in a layer & 0.0065 & 5.3\% & 2.00 & 0.41\\
noise, 1.0 of spread & 0.0367 & 16.4\% & 6.64 & 1.35\\
write for another function & 0.0205 & 13.5\% & 5.82 & 1.18\\
coefficients permuted & 0.1304 & 36.3\% & 24.0 & 4.89\\
scale-matched random & 0.1011 & 33.3\% & 18.6 & 3.79\\
\bottomrule
\end{tabular}
\caption{\textbf{The benefit comes from the written edge shapes, not their scale.} Written weights perturbed before the same 1000 L-BFGS steps (57 main functions, exploratory). End nRMSE: median over functions; failed: share of runs above nRMSE 0.5; ratios: paired geometric means at the end, against WSP and against the \texttt{pykan} default. Scale-matched random keeps each edge's $s_b$, $s_s$ and the mean and spread of its coefficients.}
\label{tab:ablate}
\end{table}

\paragraph{Ablations.}
\Cref{tab:ablate} perturbs the written weights before training.
Keeping each edge's scale parameters and the mean and spread of its coefficients but drawing the coefficients at random, or permuting them within the edge, removes the benefit: these starts end 19--24$\times$ above WSP and 3.8--4.9$\times$ above the default, and a third of their runs fail.
A write for another function of the same shape that shares no part with the target does not differ significantly from the default (1.18$\times$, CI [0.83, 1.79]); it is better than the default when the other function has a nearly collinear part (0.81$\times$, 24 functions) and worse when it has none (1.57$\times$, 33 functions).
These controls tie the benefit to the written edge shapes and to the target, not to the scale of the weights.
Shuffling the edges within a layer, or keeping only the first or only the last written layer, costs a factor of 1.6--2.0 but still ends at 0.33--0.41$\times$ the default, so placing each piece on the right edge accounts for about a factor of 2 of the benefit; on family A neither the first layer alone (1.13$\times$, CI [0.84, 1.46]) nor the last layer alone (0.99$\times$, CI [0.60, 1.41]) differs significantly from the full write, whereas family B needs both.
Noise of 0.1 or 0.3 times the spread of each weight tensor costs 1.2--1.5$\times$, and noise of the full spread removes the benefit (1.35$\times$ the default, CI [0.97, 1.83]).

\subsection{Which parameterization is easier to write?}
\label{sec:contrasts}
\Cref{tab:contrasts} gives the pre-registered contrasts.
In C1, with the \emph{same} structure sentence, written KANs have 0.71$\times$ the error of written MLPs and win on 41 of 57 functions.
Exploratory comparisons agree.
\texttt{kan} and \texttt{kan\_nostruct} both beat both MLP conditions: 0.56--0.58$\times$ against \texttt{mlp} and 0.71--0.73$\times$ against \texttt{mlp\_skel}, with all CIs below 1.
The structure sentence helps the MLP a little (0.79$\times$, CI [0.71, 0.88]) and does not help the KAN (C2).
A shape that cannot represent the target is about 4$\times$ worse (C3), which reflects capacity rather than writing.
On the 10 standard tasks the direction is the same (ratios 0.6--0.7, sample~1), but with only 10 functions most comparisons are not significant.

\subsection{Written weights without training}
\label{sec:sweep}
Without any training, how good is a written network compared with one trained on the same points?
\Cref{tab:sweep} varies the number of shown points $n$ and gives the writer and the optimizer the same points and standardization.
Written KANs do not differ significantly from trained KANs at $n=10$ and $n=40$ and win on more functions at $n=20$ (39/57, sign test $p=0.008$), although the CI of the ratio there (0.73$\times$, [0.53, 1.01]) includes 1.
Regularizing the trained KAN by cross-validation on the $n$ points does not change this (written / trained: 0.96$\times$ at $n=10$; 0.64$\times$, 41/57, $p=0.001$ at $n=20$).
At $n=100$, training is 3$\times$ more accurate.
Trained MLPs are the strongest baseline, however: written KANs do not beat the best trained network at any $n$ (at $n=20$: 1.37$\times$, 23/57, n.s.), and written MLPs lose to trained MLPs everywhere (1.25--3.43$\times$).
Without training, WSP is competitive with gradient training only for KANs and only with few points, which is why we use it as an initialization (\cref{sec:warmstart}).
Across $n\geq20$, written KANs have 0.48--0.64$\times$ the error of written MLPs, consistent with C1.

\subsection{Generality of WSP initialization}
\label{sec:general}

\Cref{tab:general} repeats the initialization benchmark under the variations that initialization studies usually report.

\paragraph{Generic shapes.}
When the writer is not told the shape of the target and every function gets the same network, WSP initialization still ends below every single-start initialization on each generic shape in \cref{tab:general}.
The margin depends on how easy the network is to train from random starts.
On the $[2,5,1]$ network with $G{=}5$, which random starts already train well, the default already reaches nRMSE 0.05 on all 57 functions, and WSP has 0.61$\times$ its error (41/57) and 0.66$\times$ that of the best of ten restarts (40/57); WSP itself reaches 0.05 on 53 functions.
With a finer grid ($G{=}10$) or more depth, random starts fail more often and WSP keeps a large margin: 0.20$\times$ the default and 0.17$\times$ the best of ten with $G{=}10$, and 0.48$\times$ and 0.38$\times$ on the $[2,8,8,1]$ network.
On these shapes random starts rarely fail (0--4\% of runs above nRMSE 0.5, except for the Glorot-style and LeCun-style schemes), and WSP does not lower that share; its gain there is a lower error, not fewer failures.
WSP initialization keeps its lower error without the structure sentence, consistent with C2.

\paragraph{Adam.}
Under Adam, random starts converge more slowly, and WSP initialization beats every alternative on the main shapes, including the best of ten restarts (0.36$\times$, 41/57 after 2000 steps; 0.12$\times$ after 1000).
It also fails less often: 1.8\% of written runs end above nRMSE 0.5, against 5.3\% for the default, 4--7\% for the power-law schemes and 39--40\% for the Glorot-style and LeCun-style schemes.
Under Adam, however, random starts of the same function do not vary much (median spread 2.1--2.3$\times$ for the default and power-law schemes), and the spread of the written starts is similar (2.8$\times$).
Logging the test error after every step shows that WSP also needs fewer steps (\cref{fig:teaser}(a)).
Within 300 steps, 111 of the 171 written runs reach nRMSE 0.05 and none of the 1710 random-start runs does; the default needs a median of 718 steps to reach the error that the written KAN has before training.
A head start alone does not explain this: the KAN pretrained on the 40 points starts at a similar error (0.22 against 0.19) but ends at 0.059 after 2000 steps, which WSP initialization reaches within about 110; the pretrained KAN starts with 24 functions below 0.05 and adds three in 2000 steps.
Under L-BFGS every start settles within a few dozen steps, so there the gain is where training ends rather than how fast.

\paragraph{Feynman equations.}
On the 20 Feynman equations, written networks start 6--8$\times$ more accurate than random ones (step-0 ratios 0.13--0.18), but after training WSP does not differ significantly from the default (0.82$\times$, CI [0.35, 1.83]), the best of ten, the power-law schemes or pretraining, and is better only than the LeCun-style scheme (0.31$\times$, CI [0.12, 0.73]).
These targets are not built from the univariate parts of the main set, and on them the head start does not survive training.

\paragraph{Neural tangent kernel.}
We count eigenvalues above $10^{-10}$ times the largest as nonzero, define the condition number as the ratio of the largest to the smallest nonzero eigenvalue and the effective rank as $(\sum_i\lambda_i)^2/\sum_i\lambda_i^2$, and report medians over functions.
At initialization, written networks have the largest NTK (top eigenvalue about 650) and the best condition number (about $1.5\times10^8$, against $10^9$ to $8\times10^9$ for the other schemes), but fewer nonzero eigenvalues (40, against 52--100) and an effective rank of 4.2, between the default (1.75) and the Glorot-style (5.8) and LeCun-style (8.0) schemes.
Rigas et al.\ linked their successful schemes to a well-conditioned NTK~\cite{rigas2026kaninit}.
On this shape the spread of the spectrum does not order the initializations by their final error: the LeCun-style scheme has the most spread-out kernel and ends worst, although the written networks, which end best, also have the best condition number.
The initial residual of the written networks is about 5$\times$ smaller than that of random starts (median norm 2.1 against 10--15), but it is not concentrated more in the leading NTK eigenvectors: the top 10 carry 73\% of its energy, against 90\% for the default, 90\% for both power-law schemes, 86\% for the Glorot-style, 74\% for the LeCun-style and 45\% for the pretrained start.

\section{Discussion}
\label{sec:discussion}

\paragraph{Why are KANs easier to write?}
In a KAN, each univariate piece of the target corresponds to one edge function, so a correct guess about the target translates directly into a few edges, and the remaining error lies in local coefficient values.
In an MLP the same piece is spread across dense weights, and a rough guess does not translate into any small set of them.
This explanation fits C1 and the sweep in \cref{sec:sweep}, but we have not tested it directly.

\paragraph{Relation to Rigas et al.}
Rigas et al.~\cite{rigas2026kaninit} showed that KAN training depends strongly on initialization and improved it by choosing the scale of the initial weights.
On our benchmark, their schemes do not reliably lower the share of failed runs (13--27\% under L-BFGS, against 10\% for the default), while a written start lowers it under both L-BFGS and the Adam setting they used.
This comparison uses our reimplementation of their schemes, 100 training points instead of their 4000, and small networks shaped like the targets; on the generic shapes, including their $[2,8,8,1]$ network, random starts rarely fail and WSP does not lower the failure share.
On networks shaped like the targets, setting the content of a KAN start reduced failed runs under both optimizers, while setting its scale did not under L-BFGS.

\paragraph{Limitations.}
The main functions were built to match KAN skeletons, which places them in the target class that favors KANs~\cite{ni2026kancod}.
All main functions have two inputs; the Feynman check adds six with three.
The writer is a single model family (Claude).
The initialization benchmark is exploratory, uses small KANs trained with L-BFGS or Adam, and compares with our reimplementation of the schemes of Rigas et al.~\cite{rigas2026kaninit}.
The trained baselines use one configuration per architecture; a cross-validated regularization check, run only for $n\in\{10,20\}$, leaves the conclusions unchanged.
The benefit shrinks when random starts already train well: on the generic shapes random starts rarely fail, and on the $[2,5,1]$ network with $G{=}5$ WSP reaches nRMSE 0.05 on fewer functions than the default (53 against 57). On the Feynman equations the benefit does not survive training.
The failure and spread measures were defined after the results were known, and the spread of WSP includes the variation between LLM writes.
Direct numeric writing does not scale, since the reply must list every parameter; larger KANs would require the LLM to write programs that emit weights, as in~\cite{takehi2026wsp}.

\section{Conclusion}
\label{sec:conclusion}
We introduced WSP initialization for KANs: an LLM sees 40 samples of the target and writes every weight of the network in one reply, and standard training starts from these weights.
On 57 random compositions, written starts fail in 2\% of L-BFGS runs, against 10\% for the \texttt{pykan} default and 13--27\% for the scale-based schemes of Rigas et al.; one written start ends at 1.09$\times$ the error of the best of ten random restarts under L-BFGS (CI [0.74, 1.61]) and at 0.36$\times$ under Adam.
These results hold for two-variable compositions of simple univariate parts with few training points; on the Feynman equations the benefit does not survive training.
Written KANs are also more accurate than written MLPs at equal parameters and structural information.
We expect WSP initialization to be most useful where each training run is expensive and restarts are not an option.
Extending it to larger KANs, through programs that emit the weights, and to targets that are not compositions of simple univariate parts are the next steps.

{
    \small
    \bibliographystyle{ieeenat_fullname}
    \bibliography{main}

@misc{takehi2026wsp,
  title  = {Sparks of Weight-Space Programming: {LLMs} can natively read \& write neural network weights},
  author = {Takehi, Rikiya and Teoh, Jayden and Zhang, Alex and Khattab, Omar},
  year   = {2026},
  note   = {Blog post, \url{https://rikiyat.github.io/blog/weight-space-programming/}. Logs: \url{https://github.com/RikiyaT/lm_understand-logs}}
}

@article{liu2024kan,
  title   = {{KAN}: Kolmogorov--Arnold Networks},
  author  = {Liu, Ziming and others},
  journal = {arXiv preprint arXiv:2404.19756},
  year    = {2024}
}

@article{liu2024kan2,
  title   = {{KAN} 2.0: Kolmogorov-Arnold Networks Meet Science},
  author  = {Liu, Ziming and others},
  journal = {arXiv preprint arXiv:2408.10205},
  year    = {2024}
}

@inproceedings{lindner2023tracr,
  title     = {Tracr: Compiled Transformers as a Laboratory for Interpretability},
  author    = {Lindner, David and others},
  booktitle = {NeurIPS},
  year      = {2023}
}

@article{ni2026kancod,
  title   = {Kolmogorov--Arnold Networks: Curse of Dimensionality and Structural Bias},
  author  = {Ni, Yunhao and Guo, Yuxin and Luo, Jie and Wu, Wenjun and Huang, Lei},
  journal = {arXiv preprint arXiv:2610.21480},
  year    = {2026}
}

@article{ahmed2026wsp,
  title   = {Can an {LLM} Actually Reason and Program about Neural Network's Weights or is it just memorization on steroids? Exploring ``Weight-Space Programming''},
  author  = {Ahmed, Nazmus Sakib},
  journal = {arXiv preprint arXiv:2611.08070},
  year    = {2026}
}

@article{goworek2026replicating,
  title   = {Replicating and Extending Weight-Space Programming: Frontier {LLMs} Compile Programs into Weights and Read Input Layers},
  author  = {Goworek, Roksana and others},
  journal = {arXiv preprint arXiv:2611.21449},
  year    = {2026}
}

@article{ok2026nontransformers,
  title   = {Weight-Space Programming Doesn't Need Transformers},
  author  = {Ok, Hyunjong and Lee, Jaeho},
  journal = {arXiv preprint arXiv:2611.22055},
  year    = {2026}
}

@article{lindholz2026medical,
  title   = {Weight-Space Programming for Medical Imaging: Do We Still Need Training Data?},
  author  = {Lindholz, Maximilian and others},
  journal = {arXiv preprint arXiv:2611.12066},
  year    = {2026}
}

@article{sato2026physics2weight,
  title   = {Physics2Weight: Direct Neural Network Architecture and Weight Generation from Physical Laws Using Large Language Models},
  author  = {Sato, Shogo and Shimada, Tomoyasu and Murasaki, Kazuhiko and Sano, Takashi},
  journal = {arXiv preprint arXiv:2611.12954},
  year    = {2026}
}

@article{li2026weightloop,
  title   = {{WeightLoop}: Weight-Space Programming with Experimental Feedback},
  author  = {Li, Mengran and others},
  journal = {arXiv preprint arXiv:2611.07319},
  year    = {2026}
}

@article{yang2024kat,
  title   = {Kolmogorov--Arnold Transformer},
  author  = {Yang, Xingyi and Wang, Xinchao},
  journal = {arXiv preprint arXiv:2409.10594},
  year    = {2024}
}

@article{raffel2025flashkat,
  title   = {{FlashKAT}: Understanding and Addressing Performance Bottlenecks in the Kolmogorov-Arnold Transformer},
  author  = {Raffel, Matthew and Chen, Lizhong},
  journal = {arXiv preprint arXiv:2505.13813},
  year    = {2025}
}

@article{shukla2024fair,
  title   = {A comprehensive and {FAIR} comparison between {MLP} and {KAN} representations for differential equations and operator networks},
  author  = {Shukla, Khemraj and others},
  journal = {arXiv preprint arXiv:2406.02917},
  year    = {2024}
}

@article{yu2024kanormlp,
  title   = {{KAN} or {MLP}: A Fairer Comparison},
  author  = {Yu, Runpeng and Yu, Weihao and Wang, Xinchao},
  journal = {arXiv preprint arXiv:2407.16674},
  year    = {2024}
}

@inproceedings{rigas2026kaninit,
  title     = {Initialization Schemes for {Kolmogorov--Arnold} Networks: An Empirical Study},
  author    = {Rigas, Spyros and Verma, Dhruv and Alexandridis, Georgios and Wang, Yixuan},
  booktitle = {International Conference on Learning Representations (ICLR)},
  year      = {2026},
  note      = {arXiv:2509.03417}
}

@article{rigas2025deeppikan,
  title   = {Training Deep Physics-Informed {Kolmogorov--Arnold} Networks},
  author  = {Rigas, Spyros and Anagnostopoulos, Fotios and Papachristou, Michalis and Alexandridis, Georgios},
  journal = {arXiv preprint arXiv:2510.23501},
  year    = {2025}
}

@article{sohail2024kantraining,
  title   = {On Training of {Kolmogorov--Arnold} Networks},
  author  = {Sohail, Shairoz},
  journal = {arXiv preprint arXiv:2411.05296},
  year    = {2024}
}

@article{harvey2026kanlex,
  title   = {Symbolic Regression with Multimodal Large Language Models and {Kolmogorov--Arnold} Networks},
  author  = {Harvey, Thomas R. and Ruehle, Fabian and Fraser-Taliente, Cristofero S. and Halverson, James},
  journal = {Machine Learning: Science and Technology},
  volume  = {7},
  number  = {4},
  pages   = {045040},
  year    = {2026},
  doi     = {10.1088/2632-2153/ae8b73},
  note    = {arXiv:2505.07956}
}

@article{kundu2026vqc,
  title   = {Weight-Space Programming of Variational Quantum Circuits: Large Language Models Write Quantum Circuit Parameters Without an Optimizer},
  author  = {Kundu, Debarshi and Ghosh, Swaroop and Honavar, Vasant},
  journal = {arXiv preprint arXiv:2611.11537},
  year    = {2026}
}
}

\end{document}